\documentclass[acmtog]{acmart}
\AtBeginDocument{%
  }

\usepackage{multirow}
\usepackage{enumitem}

\acmSubmissionID{1856}

\copyrightyear{2026}
\acmYear{2026}
\setcopyright{cc}
\setcctype{by}
\acmConference[SA Conference Papers '26]{SIGGRAPH Asia 2026 Conference Papers}{December 01--04, 2026}{Kuala Lumpur, Malaysia}
\acmBooktitle{SIGGRAPH Asia 2026 Conference Papers (SA Conference Papers '26), December 01--04, 2026, Kuala Lumpur, Malaysia}
\acmDOI{10.1145/3829340.3842279}
\acmISBN{979-8-4007-2842-6/2026/12}

\begin{document}

\title{PhysPony: Physics-Aware Global Horse Motion Reconstruction from In-the-Wild Videos}

\author{Yiming Huang}
\affiliation{  \institution{University of Pennsylvania}
\country{U.S.A.}}\email{ymhuang9@seas.upenn.edu}

\author{Siyu Li}
\affiliation{  \institution{University of Pennsylvania}
\country{U.S.A.}}\email{}

\author{Qiao Feng}
\affiliation{  \institution{University of Pennsylvania}
\country{U.S.A.}}\email{}

\author{Lingjie Liu}
\affiliation{  \institution{University of Pennsylvania}
\country{U.S.A.}}\email{lingjie.liu@seas.upenn.edu}


\begin{abstract}
Reconstructing quadruped motion from in-the-wild videos is vital for understanding animal behavior and advancing legged robot learning. However, this task remains highly challenging due to the inherent ambiguity of monocular visual cues. Existing methods primarily focus on per-frame pose recovery in camera space while neglecting global trajectory modeling, often resulting in limb ambiguity, inconsistent gait patterns, and physically implausible foot contacts. To this end, we present PhysPony, a framework that unifies global trajectory estimation, local articulation reasoning, and physics-based motion refinement for horses. PhysPony combines feedforward global trajectory estimation and local articulation reconstruction with per-sequence physics-based test-time refinement via an hSMAL template-based simulation agent guided by a mocap-pretrained tracking policy. Together, these components enable globally coherent motion with improved physical consistency and contact stability from in-the-wild videos. Extensive experiments on PASCAL, AnimalMotion, and PFERD datasets demonstrate that PhysPony substantially outperforms prior approaches in both trajectory coherence and physical plausibility. To our knowledge, PhysPony is the first framework to integrate global trajectory reconstruction and physics-based refinement for horse motion reconstruction from in-the-wild videos. The code is released at \url{https://github.com/yh2371/PhysPony}.
\end{abstract}

\ccsdesc[500]{Computing methodologies~Animation}

\keywords{Horse motion reconstruction, Physics-based motion tracking, Global trajectory estimation}
\begin{teaserfigure}
\centering
\includegraphics[width=\textwidth]{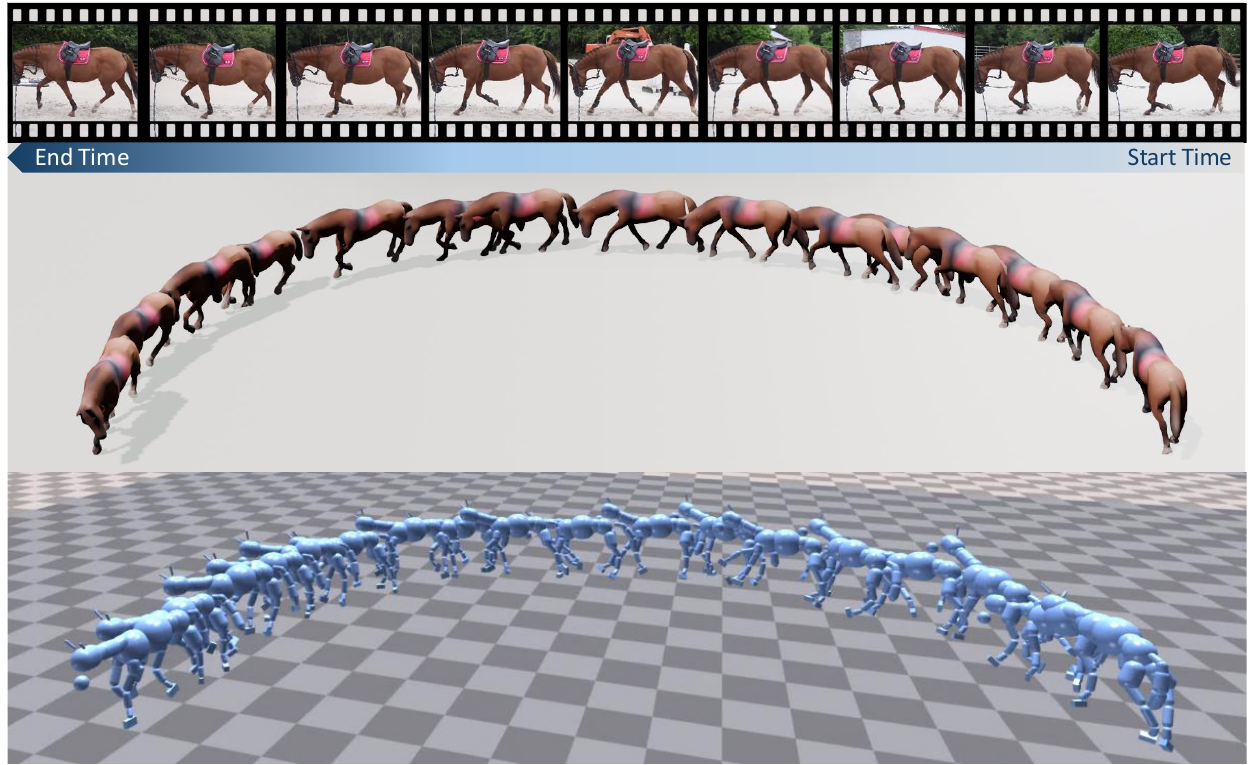}
\caption{
Given an in-the-wild video, PhysPony first reconstructs the horse’s global trajectory and local body articulation, and then performs physics-based motion refinement through a tracking controller that enforces dynamic consistency, smooth contact patterns, and physically realistic movement. Video frames proceed from right to left. 
}
  \Description{teaser}
  \label{fig:teaser}
\end{teaserfigure}


\maketitle
\section{Introduction}
\label{sec:intro}

Reconstructing motion of articulated quadruped animals from raw monocular videos is a fundamental problem for understanding animal behavior and transferring skills to legged robots~\cite{coros2011locomotion, fan2024review, zhang_slomo_2023, modeadapt, wang2025dogmolargescalemultiviewrgbd, zhao2025learning, chanesane2024reinforcementlearningwildanimal, RoboImitationPeng20}. While human motion reconstruction~\cite{shen2024gvhmr,wang2024tram, wham:cvpr:2024} has greatly benefited from large-scale studio motion capture datasets~\cite{mahmood2019amass,li2021learn,h36m_pami}, capturing animal motion in a similar controlled setting is considerably more difficult, leading to a severe scarcity of annotated 3D data. In contrast, in-the-wild videos are far more abundant and have become an important source for studying animal motion~\cite{Chen_2023_CVPR,xu2023animal3d,Joska_2021}. However, recovering coherent 4D dynamics from such in-the-wild videos remains highly challenging.

In this work, we focus on horses as a representative quadruped species, offering complex motion patterns and abundant in-the-wild video data for evaluation. Prior work on quadruped animal reconstruction has explored multiple directions. Early optimization-based pipelines improve temporal coherence by fitting meshes to visual observations, but remain computationally expensive and highly sensitive to initialization~\cite{yang_ppr_2023,yang_banmo_2022}. 
More recently, feedforward methods have been explored, where shape representations are utilized to improve generalization in unconstrained settings. Template-free representations, such as MagicPony~\cite{wu_magicpony_2023}, Lassie~\cite{yao2022lassie}, and DualPM~\cite{kaye_dualpm_2025}, learn canonical animal shape spaces directly from data. Parametric, template-based models, such as SMAL~\cite{Zuffi:CVPR:2017} and hSMAL~\cite{li2021hsmal}, have also been used to impose stronger structural constraints during reconstruction~\cite{li_dessie_2024}. Overall, these works establish useful inductive priors for quadruped shape and pose recovery. However, a significant gap remains in modeling realistic motion priors, as current approaches focus on per-frame geometry and lack the temporal or physical supervision required for coherent motion reconstruction.

Recent motion-oriented methods, such as Ponymation~\cite{sun_ponymation_2024}, attempt to learn motion priors directly from in-the-wild videos. Yet without explicit global or physical constraints, these models often produce unrealistic results, including inconsistent leg alternation, floating, or foot penetration. Moreover, no prior work has addressed the \emph{feedforward recovery of global trajectories} for quadruped animals from in-the-wild videos, limiting their applicability for downstream tasks such as robotic skill transfer or behavioral analysis.

We argue that bridging this gap requires unifying complementary forms of priors: (i) large-scale 4D vision foundation models that provide reliable global motion cues from raw videos, (ii) teacher supervision from template-based static pose priors to guide local motion reconstruction, and (iii) per-sequence physics-based refinement to enforce realistic contact and dynamics during test time. Our central insight is that combining these components enables \emph{global animal motion reconstruction in-the-wild that is both perceptually coherent and physically grounded}.

To this end, we introduce PhysPony, a unified framework for \emph{physics-aware, global horse motion reconstruction} from in-the-wild videos. At the global level, PhysPony leverages 3D and 4D foundation models (e.g., FastVGGT~\cite{shen2025fastvggt} and UniDepthV2~\cite{piccinelli2025unidepthv2}) to estimate metric-scale global root trajectories, addressing temporal inconsistency and limited global awareness in per-frame estimators. At the local level, it extracts per-frame articulation cues from 2D vision encoders~\cite{oquab2023dinov2, li_dessie_2024}, supervised by template-based static pose priors~\cite{li_dessie_2024} to disambiguate symmetric limb motions. Both global and local cues are temporally fused through rendering-based supervision and motion regularization, enabling coherent motion recovery from raw videos without 3D ground-truth annotations. Finally, PhysPony applies \emph{per-sequence physics-based test-time motion refinement}. Specifically, a \emph{mocap-pretrained tracking policy} is fine-tuned on each reconstructed sequence using an hSMAL template-based simulated agent, reducing artifacts such as floating, foot penetration, and unstable dynamics.


Extensive experiments on, PASCAL~\cite{pascal}, AnimalMotion~\cite{sun_ponymation_2024} and PFERD~\cite{li_poses_2024} datasets demonstrate that PhysPony achieves state-of-the-art performance in global horse motion reconstruction, enabling global trajectory stability while ensuring physically consistent motion dynamics.

Our main contributions are summarized as follows:

\begin{itemize}
    \item We propose a feedforward global horse motion reconstruction stage that leverages foundation models to estimate stable root trajectories and fine-grained articulation from in-the-wild videos.
    \item We design a temporal fusion framework that aggregates multi-frame cues under template-based pose priors, rendering losses, and smoothness constraints, enabling coherent motion reconstruction from in-the-wild videos without 3D labels.
    \item We incorporate per-sequence physics-based test-time motion refinement via an hSMAL template-based simulation agent and a mocap-pretrained tracking policy, ensuring physically plausible foot-ground interaction and motion dynamics.
    \item We show that PhysPony significantly improves global trajectory coherence and physical realism over prior methods.
\end{itemize}
\section{Related Work}
\label{sec:related}

\subsection{Quadruped Animal Pose Reconstruction}
Early research on quadruped animals primarily focused on per-frame pose estimation in camera space from images. Template-free

\noindent methods such as MagicPony~\cite{wu_magicpony_2023} and Lassie~\cite{yao2022lassie} learn animal shape priors using DMTet-based~\cite{shen2021dmtet} implicit representations, producing visually plausible meshes from monocular inputs. 3DFauna~\cite{li_learning_2024} further extends DMTet priors to support multiple species, while DualPM~\cite{kaye_dualpm_2025} demonstrates that canonical point maps trained on synthetic data serve as an effective shape prior. However, these learned shape priors lack explicit structural constraints, often leading to artifacts such as mesh spikes or floating points in point clouds. 

To bypass these limitations, another line of work have incorporated parametric template models, such as SMAL~\cite{Zuffi:CVPR:2017}, which provide a structured and interpretable space for animal shape and articulation. Methods like Dessie~\cite{li_dessie_2024} explicitly embed SMAL into their pipelines, stabilizing geometry and yielding more reliable pose estimates than template-free regressors. Nonetheless, all of these approaches remain largely \emph{static}, focusing on per-frame reconstruction without modeling long-range temporal dynamics or physically consistent motion.

\subsection{Quadruped Animal Motion Reconstruction}
Temporally coherent motion reconstruction from monocular animal videos has traditionally relied on computationally-heavy per-sequence optimization frameworks. BANMo~\cite{yang_banmo_2022} jointly recovers shape and motion across sequences, yielding impressive reconstructions but at the cost of high computational overhead and strong dependence on initialization. Such methods, while effective for recovering global shape and motion, are often impractical for large-scale or in-the-wild deployment. More recently, feedforward motion reconstruction methods have emerged as an alternative. Ponymation~\cite{sun_ponymation_2024} formulates the task as motion generation by training a motion VAE\cite{zhai2018autoencoder} on horse videos in an unsupervised manner, while DASR~\cite{tan2023distilling} distills a pre-trained neural field to enable feedforward motion prediction. Despite these advances, existing approaches operate purely in camera space, without modeling global trajectories or enforcing physics plausibility. Hence, the reconstructed sequences often suffer from artifacts such as foot sliding and implausible transitions. These limitations highlight the need for methods that move beyond camera-space prediction to incorporate both global motion reasoning and physical grounding for realistic quadruped dynamics.

\subsection{Physics-based Animal Motion Refinement}

Physics has been extensively leveraged to correct motion artifacts and improve realism in reconstructed sequences. Physics-based optimization for quadruped animals has targeted different aspects of realism. Articulation-based methods such as PPR~\cite{yang_ppr_2023}, PhysAvatar~\cite{zheng2024physavatar}, and AKD~\cite{li_articulated_2025} optimize skeletal motion under physical constraints, while deformation-based methods such as PhysRig~\cite{zhang2025physrig} optimize elastic body deformation under given motion. Our work follows the articulation-focused setting, refining the underlying skeletal motion that drives the template geometry, together with global motion and contacts. While effective for refining artifacts, such optimization-based methods can remain sensitive to initialization and susceptible to local minima, particularly when applied to noisy inputs.


For humanoids, imitation learning–based approaches~\cite{peng_deepmimic_2018, luo2023perpetual, luouniversal, peng2022ase, peng2021amp,huang2025modskill, feng2025physhmr, zhang2025plug, 2018-TOG-SFV, videomimic} have demonstrated that tracking policies trained on motion capture references can reproduce physically plausible behaviors with high stability. Inspired by these advances, we argue that even though motion capture data for quadruped animals, such as horses~\cite{li_poses_2024}, are limited in scale, they can still serve as effective physical priors for test-time motion refinement. As such, we design a simulated horse agent based on the hSMAL model ~\cite{li2021hsmal} that is stable for policy learning and capable of capturing realistic dynamics. We train a unified tracking policy on a small set of horse mocap data~\cite{li_poses_2024}, which is then reused and finetuned during test-time optimization to refine visually reconstructed motion, achieving physically consistent trajectories in global space.
\section{Preliminaries}

\subsection{The hSMAL Template Model}
\label{sec:smal}

Parametric animal models provide a compact and interpretable way to represent articulated shape and pose. For quadrupeds, the \emph{Skinned Multi-Animal Linear} (SMAL) model~\cite{Zuffi:CVPR:2017} serves as a standard template, capturing multiple species via low-dimensional shape and pose parameters. For horses specifically, the hSMAL model~\cite{li2021hsmal} extends SMAL to provide a more anatomically accurate template. 

\begin{figure}[!htbp]
\vspace{-4mm}
\includegraphics[width=0.8\linewidth]{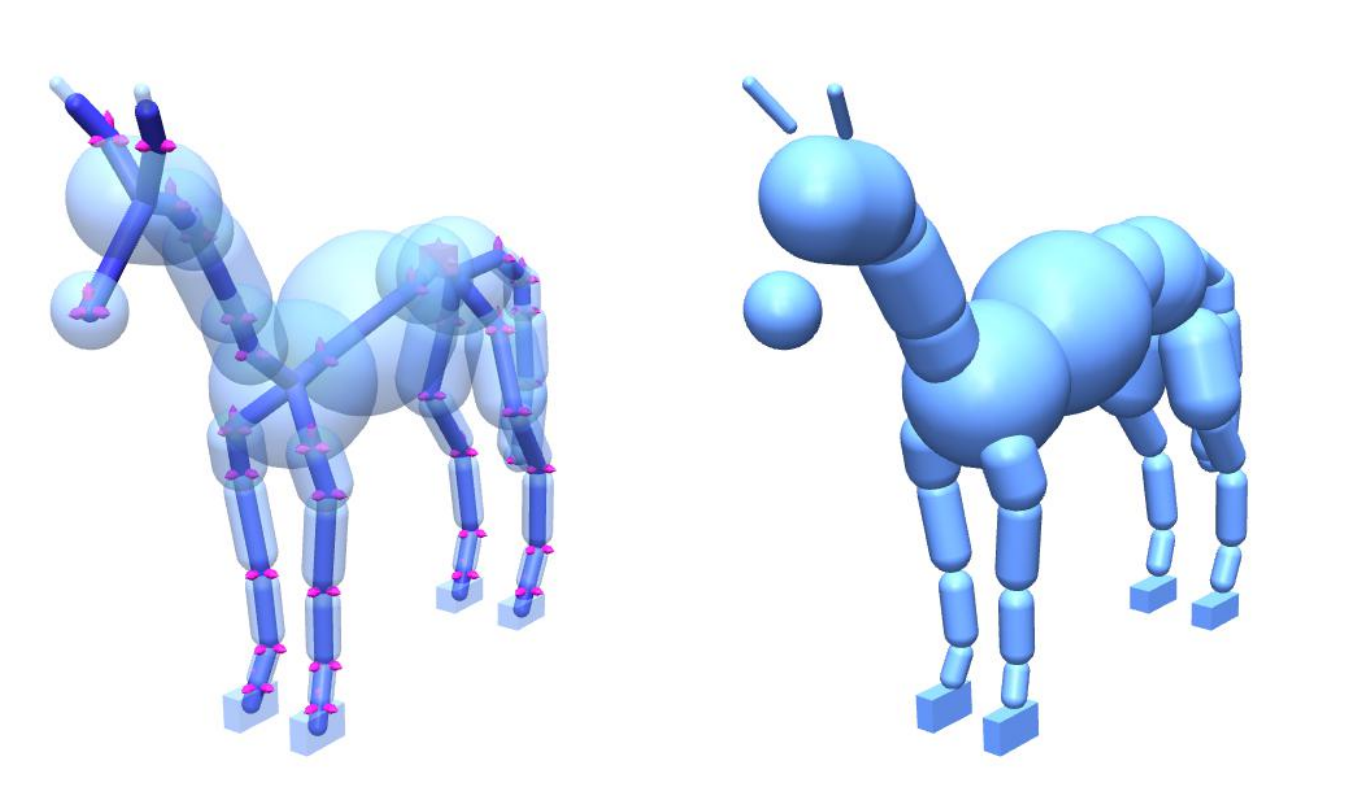}
\vspace{-4mm}
\caption{The hSMAL simulation agent. Right: mesh appearance. Left: articulated
skeleton with joint locations.}
\label{fig:hsmal}
\end{figure}

To construct a simulation-ready kinematic model, we instantiate a physically consistent horse agent based on the mean hSMAL shape. As shown in Fig.~\ref{fig:hsmal}, the resulting model contains 36 joints, 35 of which are actuated, resulting in a total of 105 degrees of freedom (DoF), covering full-body articulation including the neck, spine, tail, and all four limbs. We embed this kinematic model into the IsaacGym physics engine~\cite{makoviychuk2021isaac, peng2025mimickit}, enabling efficient parallel simulation for reinforcement learning. Please refer to supplementary for more details.

\vspace{-5mm}

\begin{figure*}[t]
\centering
\includegraphics[width=\linewidth]{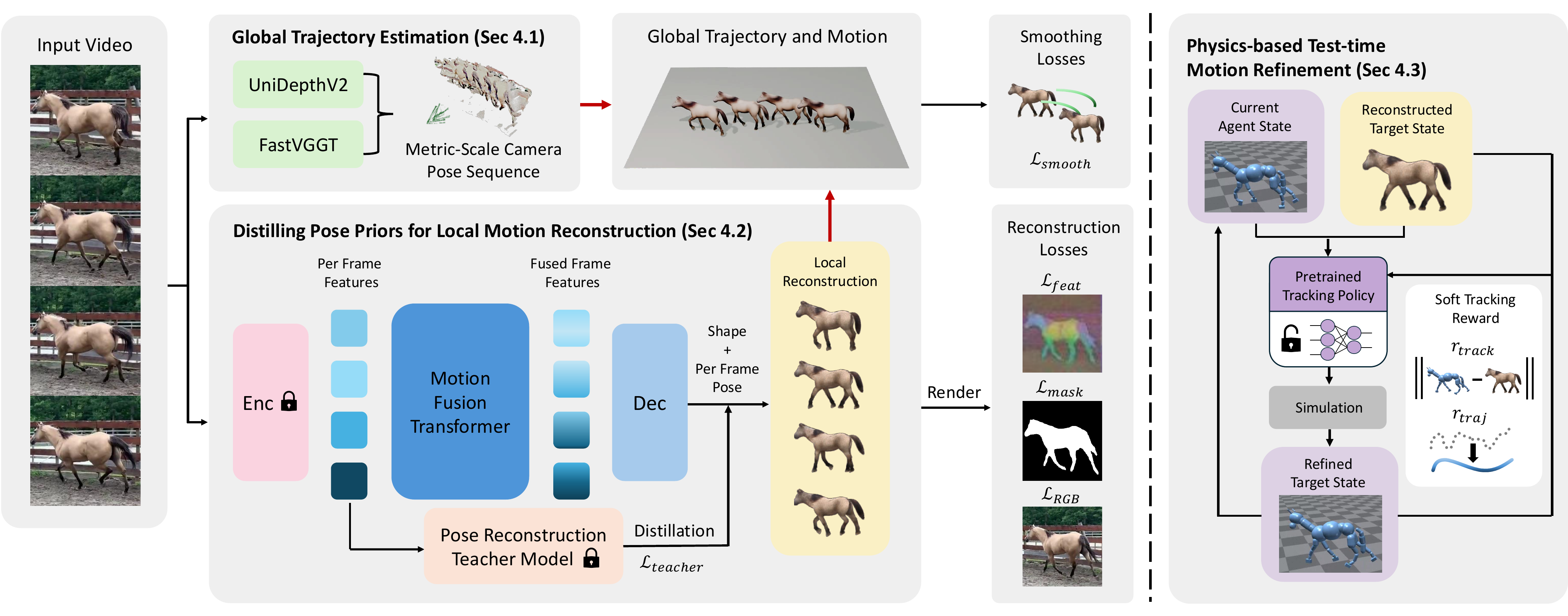}
\caption{Given a video of a horse, PhysPony first leverages 4D vision foundation models~\cite{shen2025fastvggt, piccinelli2025unidepthv2} to recover a metric-scale camera pose sequence (Sec.~\ref{sec:global}) A motion fusion transformer then aggregates per-frame features from a pretrained image encoder~\cite{li_dessie_2024} to estimate shape and local motion in camera space (Sec.~\ref{sec:distill}). Combining global trajectory with local articulation yields a full motion reconstruction. Finally, per-sequence test-time refinement fine-tunes a mocap-pretrained tracking policy in simulation using standard tracking ($r_{\text{track}}$) and soft trajectory ($r_{\text{traj}}$) rewards to reduce artifacts and produce physically refined motion (Sec.~\ref{sec:phys})}
\label{fig:method}
\end{figure*}

\subsection{Motion Imitation Learning}

Given a reference motion sequence of $T$ frames, $\{\hat{q}_{1:T}\}$, a motion imitation policy $\pi_{\text{track}}$ aims to control a simulated agent to imitate the reference motion within a physics environment. We model this as a Markov Decision Process (MDP) $\mathcal{M} = \langle \mathcal{S}, \mathcal{A}, P_{\text{phys}}, r, \gamma \rangle$, where $\mathcal{S}$, $\mathcal{A}$, $P_{\text{phys}}$, $r$, and $\gamma$ denote the state space, action space, transition dynamics, reward function, and discount factor, respectively. The state of the agent $s_t$ at timestep $t$ consists of the proprioceptive state $s_t^{p}$ and the reference state $s_t^{r}$. The proprioceptive component encodes the simulated configuration:
\[
s_t^{p} = (\theta_t, p_t, v_t, \omega_t),
\]
where $\theta_t$, $p_t$, $v_t$, and $\omega_t$ denote the current joint rotations, root position, linear velocity, and angular velocity, respectively.  
The reference component describes the next-frame target and its difference from the current state:
\small
\[
s_t^{r} = (\hat{\theta}_{t+1} \ominus \theta_t,\; \hat{p}_{t+1} - p_t,\; \hat{v}_{t+1} - v_t,\; \hat{\omega}_{t+1} - \omega_t,\; \hat{\theta}_{t+1},\; \hat{p}_{t+1}),
\]
\normalsize
where $\ominus$ denotes rotational difference. Both $s_t^p$ and $s_t^r$ are canonicalized in the agent’s local frame.  
The action $a_t$ specifies per-joint proportional-derivative (PD) control targets\cite{borase2021review}. The policy is trained using Proximal Policy Optimization (PPO)~\cite{schulman2017proximalpolicyoptimizationalgorithms, schulman2015trust} to maximize the expected discounted return $\mathbb{E}[\sum_t \gamma^t r_t]$ via an imitation reward~\cite{peng_deepmimic_2018}.

\section{Method}

Given an input monocular video $\{I_t\}_{t=1}^T$, PhysPony predicts a sequence of hSMAL parameters $\{\theta_t, \beta, \pi_t\}_{t=1}^T$ together with transformations $\{g_t\}_{t=1}^T$ that map from camera space to metric world space. Here, $\beta$ denotes the shape parameters, $\theta_t$ the body joint rotations, and $\pi_t$ the root pose in camera coordinates. As shown in Fig.~\ref{fig:method}, our approach integrates vision foundation models, template-based pose priors, and physics-based motion refinement to form a physics-aware, global horse motion reconstruction framework. The method operates in three stages. First, we recover metrically scaled root trajectories by aligning camera trajectories predicted by FastVGGT~\cite{shen2025fastvggt} with metric depth estimates from UniDepthV2~\cite{piccinelli2025unidepthv2} (Sec.~\ref{sec:global}). This provides stable, globally consistent motion in world coordinates. Next, we infer per-frame hSMAL parameters in camera space using pretrained 2D vision encoders~\cite{li_dessie_2024, oquab2023dinov2}, supervised through distillation from the template-based pose prior Dessie~\cite{li_dessie_2024}, combined with rendering and temporal consistency losses (Sec.~\ref{sec:distill}). Finally, we enforce physics plausibility via test-time optimization in a physics simulator, where a pretrained tracking policy is finetuned to  regularize the reconstructed motion to ensure realistic ground contact, smooth transitions, and physically plausible dynamics (Sec.~\ref{sec:phys}).


\subsection{Global Trajectory Estimation}
\label{sec:global}
We begin by estimating camera trajectories using FastVGGT, a foundation model for video-based global geometry reconstruction. FastVGGT predicts camera translations $\hat{r}_t \in \mathbb{R}^3$ and orientations $\hat{R}_t \in SO(3)$ over arbitrary temporal windows. To promote continuity across windows, we process the video in overlapping segments of length $W=20$ with stride $5$, and align the resulting camera poses via iterative closest point (ICP)~\cite{zhang2021fast} on the recovered root trajectories. This reduces discontinuities and produces a consistent orientation across segments.

Because FastVGGT estimates are defined only up to scale and are subject to weak-perspective ambiguity, we recover metric scale by following TRAM~\cite{wang2024tram} and aligning the predicted trajectories to metric depth maps from UniDepthV2~\cite{piccinelli2025unidepthv2}. Given estimated depths $\hat{d}_t$ and metric depths $d_t^{\text{metric}}$, we compute a global scale factor $s$ by minimizing:
\begin{equation}
    s^* = \arg\min_{s} \sum_t \| s \cdot \hat{d}_t - d_t^{\text{metric}} \|^2 
\end{equation}
The resulting transformation, parameterized by scale $s$, rotation $R$, and translation $t$, is applied to transform root trajectories from camera-space to global space. We denote the per-frame camera-to-world transformations as $\{ g_t \}_{t=1}^T$. 

\subsection{Distilling Pose Priors for Local Motion Reconstruction}
\label{sec:distill}
With the camera-to-world transformation established, we next estimate per-frame articulation and shape in camera space. Motion reconstruction from in-the-wild videos is inherently ambiguous due to occlusions, limited viewpoints, and the absence of ground-truth 3D supervision. Our key insight is that, in the absence of reliable motion priors, reconstruction can be effectively constrained by strong pose priors. To this end, we distill knowledge from Dessie~\cite{li_dessie_2024}, which encodes a mocap-informed, template-based pose prior for single-image animal pose prediction. Concretely, we freeze the Dessie image encoders and train a cross-frame motion fusion transformer $F_\phi$ that operates on latent features $z_t$ extracted from video frames. The transformer aggregates temporal information to produce a consistent sequence-level shape $\hat{\beta}$ along with per-frame articulations $(\hat{\theta}_t, \hat{\pi}_t)$.

The supervision is threefold. First, teacher losses encourage agreement with predictions from the pose prior:
\small
\begin{equation}
    \mathcal{L}_{\text{teacher}} = \sum_t \| \hat{\theta}_t - \theta_t^{\text{Dessie}} \|^2 + \| \hat{\beta} - \bar{\beta}_{t}^{\text{Dessie}} \|^2+ \|\hat{\pi}_t - \pi_{t}^{\text{Dessie}} \|^2
\end{equation}
\normalsize

Second, following prior work~\cite{wu_magicpony_2023, sun_ponymation_2024}, we define learnable texture fields and DINO feature fields on the hSMAL template mesh. We supervise these fields along with shape and pose prediction via differentiable rendering by projecting reconstructed meshes into the image plane and enforcing photometric consistency~\cite{ravi2020pytorch3d}:
\begin{equation}
    \mathcal{L}_{\text{RGB}} = \sum_t \| \Pi(\hat{M}_t) - I_t \|^{2} 
\end{equation}
where $\Pi(\cdot)$ denotes the renderer and $\hat{M}_t$ is the reconstructed mesh.

For silhouette supervision, we compute the loss between the predicted silhouette, denoted as $\Pi(\hat{S}_t)$, and the ground truth mask $S_t^{\text{mask}}$:
\begin{equation}
    \mathcal{L}_{\text{mask}} = \sum_t \|\Pi(\hat{S}_t)-\, S_t^{\text{mask}}\|^{2}
\end{equation}

To align the rendered feature fields, $\hat{\Phi}_t$,  with image semantics, we apply a feature-matching loss:
\begin{equation}
    \mathcal{L}_{\text{feat}} = \sum_t \| (\hat{\Phi}_t - \Phi_t') \|^2
\end{equation}
where $\Phi_t'$ is the PCA-reduced DINO feature map~\cite{oquab2023dinov2,wu_magicpony_2023}.

The overall rendering objective combines all three terms:
\begin{equation}
    \mathcal{L}_{\text{render}} =
    \lambda_{\text{RGB}} \mathcal{L}_{\text{RGB}} +
    \lambda_{\text{mask}} \mathcal{L}_{\text{mask}} +
    \lambda_{\text{feat}} \mathcal{L}_{\text{feat}}
\end{equation}

Finally, we regularize the reconstructed trajectories with temporal constraints on the back-projected global root trajectories. To encourage continuity, we impose the following smoothness loss: 
\begin{equation}
\begin{split}
    \mathcal{L}_{\text{smooth}} &= \sum_t \| (g_{t+1}\hat{\pi}_{t+1}) - (g_t\hat{\pi}_t) \|^2 \\
    + &\sum_t \small {\max \big( 0, \| (g_{t+\Delta }\hat{\pi}_{t+\Delta } - g_t\hat{\pi}_{t})/\Delta  \| - \delta \big)}
    \end{split}
\end{equation}  
where the first term penalizes large differences between consecutive global poses. The second term applies a hinge loss on global velocity where $\delta$ is a velocity threshold derived from horse motion statistics. This smoothness loss aims to suppress implausible jumps or accelerations in global motion.  

The overall fusion objective therefore combines teacher supervision, rendering losses, and temporal regularization:  
\begin{equation}
    \mathcal{L}_{\text{fusion}} = 
    \mathcal{L}_{\text{teacher}} + 
    \lambda_r \mathcal{L}_{\text{render}} + 
    \lambda_s \mathcal{L}_{\text{smooth}},
\end{equation}  
where $\lambda_r, \lambda_s$ balance the relative contributions of the different terms. Together, these objectives yield temporally coherent global trajectories that remain faithful to visual evidence while being constrained by strong parametric pose priors.

\subsection{Physics-Based Test-time Motion Refinement}
\label{sec:phys}

Although temporally fused, the reconstructed motions remain purely kinematic and may exhibit artifacts such as foot sliding, floating or penetrating feet, and unstable accelerations. Global trajectories can also drift or deviate from physically feasible motion due to visual noise. To correct these issues, we introduce a physics-based test-time optimization stage that refines the reconstructed sequences under realistic dynamics. We leverage our simulated horse agent (Sec.~\ref{sec:smal}) and a \emph{mocap-pretrained tracking policy} trained on a subset of horse mocap sequences~\cite{li2024poses} using DeepMimic-based imitation rewards~\cite{peng_deepmimic_2018}. This policy serves as a reusable dynamics prior capable of producing stable and physically consistent behaviors. During test time, we initialize the simulator with the reconstructed kinematic trajectory and finetune the tracking policy by maximizing a soft physics-guided reward term:
\begin{equation}
\mathcal{L}_{\text{phys}} = 
\lambda_{\text{track}} r_{\text{track}} + 
\lambda_{\text{traj}} r_{\text{traj}} + 
\lambda_{\text{power}} r_{\text{power}},
\end{equation}
where $r_{\text{track}}$ encourages imitation of the kinematic motion~\cite{peng_deepmimic_2018}, $r_{\text{traj}}$ enforces trajectory coherence and heading alignment, and $r_{\text{power}}$ regularizes joint torques for stability~\cite{luo2023perpetual}.\\

\paragraph{Soft Trajectory Reward.}
Unlike standard motion tracking, which assumes perfect reference trajectories from mocap, our reconstruction kinematic sequence often contain artifacts such as floating, foot sliding, or jitter. Directly enforcing exact position matching can therefore overconstrain the optimization and cause unnatural corrections. To address this, we introduce a \emph{soft trajectory reward}, $r_{\text{traj}}$, that aligns overall motion trends, such as direction, speed, and curvature, without requiring exact positional correspondence:
\begin{equation}
r_{\text{traj}} = 
w_h r_{\text{heading}} + 
w_s r_{\text{speed}} + 
w_t r_{\text{trend}}.
\end{equation}
The heading term encourages the simulated and reference motions to share similar velocity directions:
\begin{equation}
r_{\text{heading}} = 
\exp\!\big(-\alpha_h (1 - \tfrac{v_t \cdot \hat{v}_t}{\|v_t\|\|\hat{v}_t\| + \epsilon})\big),
\end{equation}
where $v_t$ and $\hat{v}_t$ denote the simulated and reference root velocities, and $\alpha_h$ controls sensitivity to direction misalignment.  
The speed term encourages magnitude consistency while tolerating local noise:
\begin{equation}
r_{\text{speed}} = 
\exp\!\big(-\alpha_s |\|v_t\| - \|\hat{v}_t\||\big),
\end{equation}
with $\alpha_s$ scaling the tolerance to speed differences.  
Finally, the trend term encourages the simulated velocity direction to align with the short-horizon trend of the reference motion, estimated using a lookahead position $\hat{p}_{t+\Delta}$\cite{kwon2005receding}:
\begin{equation}
r_{\text{trend}} = 
\exp\!\big(-\alpha_t (1 - 
\tfrac{v_t \cdot (\hat{p}_{t+\Delta} - \hat{p}_t)}
{\|v_t\| \| \hat{p}_{t+\Delta} - \hat{p}_t \| + \epsilon})\big),
\end{equation}
where $\Delta$ denotes the lookahead time window. This term rewards consistent trajectory curvature and discourages long-term drift.

By combining these soft terms, $r_{\text{traj}}$ emphasizes global direction and motion coherence rather than absolute alignment, allowing the policy to correct noisy or incomplete trajectories while preserving realistic locomotion dynamics. 
\section{Evaluation}
\paragraph{Experiment Settings.}
We compare PhysPony with MagicPony~\cite{wu_magicpony_2023}, a per-frame image-to-mesh reconstruction method, and Ponymation~\cite{sun_ponymation_2024}, a feedforward video-based reconstruction model.

We evaluate across two settings: (1) kinematic pose fidelity and (2) global motion quality. The first setting measures per-frame articulation accuracy, evaluating how well reconstructed poses align with 2D keypoints and silhouettes in image space. The second setting assesses the feasibility of reconstructed global trajectories, motion smoothness, and overall physical plausibility. Since prior methods, MagicPony~\cite{wu_magicpony_2023} and Ponymation~\cite{sun_ponymation_2024}, are not globally aware and predict poses only in the camera coordinate frame, we apply the same camera-to-world transformations estimated in our framework to back-project their camera-space predictions into metric world space, enabling consistent global evaluation across all methods.

\paragraph{Datasets.}
For evaluation of \textit{kinematic image-to-mesh reconstruction}, we use the PASCAL~\cite{pascal} dataset, which provides annotated horse keypoints and silhouettes under diverse viewpoints and scene, enabling comparison of per-frame pose accuracy with existing feedforward models. For evaluation of \textit{motion reconstruction on in-the-wild videos}, we use the AnimalMotion dataset~\cite{sun_ponymation_2024}, which contains diverse and unconstrained horse motion sequences that enable assessment of motion smoothness and physical realism in challenging real-world scenarios. Since both PASCAL and AnimalMotion lack 3D ground-truth annotations, for evaluation of \textit{3D global motion accuracy and physical plausibility} we use a set of 37 held-out mocap sequences with paired videos from the PFERD dataset~\cite{li_poses_2024}. These sequences are excluded from the data used to pretrain the physics correction policy. The videos are sampled at 30 FPS and range from 16 to 248 frames in length. Together, these datasets provide a comprehensive evaluation of PhysPony across both static reconstruction accuracy and dynamic motion quality.

\paragraph{Implementation Details.} 
PhysPony is trained in three stages. First, a warm-up phase optimizes per-frame texture, feature-field, and silhouette reconstruction using rendering supervision only. We use loss weights of 10.0, 1.0, and 10.0 for mask, RGB, and DINO-feature supervision, respectively. Second, the motion fusion transformer is trained with full supervision from teacher distillation, rendering loss, and temporal smoothness regularization to enforce coherent local articulation. Specifically, full training adds articulation, shape, and camera-reconstruction teacher losses with weights 100.0, 100.0, and 10.0, respectively, and a smoothness loss with weight 1.0. The first two stages are trained on the AnimalMotion training set with Adam at a learning rate of $10^{-4}$, batch size 1, using 10-frame sequences. Finally, the kinematic outputs are refined through physics-based test-time optimization using a mocap-pretrained tracking policy, incorporating the soft trajectory reward described in Sec.~\ref{sec:phys}. The tracking policy is pretrained on 256 mocap sequences from the PFERD dataset, each sampled at 30 FPS and truncated to 100 frames in length. Joint actuator $K_p$, $K_d$, and torque limits are tuned once during mocap pretraining and kept fixed for all test sequences. PPO uses a fixed clip ratio of 0.2, discount factor 0.99, GAE $\lambda=0.95$, action standard deviation 0.05, and SGD optimization, with learning rates of $10^{-7}$ for universal pretraining and $10^{-5}$ for per-sequence fine-tuning. The refinement reward weights are fixed across all sequences: pose 0.5, joint velocity 0.1, root pose 0.15, root velocity 0.1, keypoint 0.15, and trajectory following 0.1. All reconstruction and physics hyperparameters are shared across experiments. Additional implementation details are provided in the supplemental material.
\paragraph{Runtime.} On a single NVIDIA L40 GPU, feedforward reconstruction requires 0.92 s/frame for FastVGGT, 0.47 s/frame for UniDepthV2 alignment, and 0.50 s/frame for local motion reconstruction on average. Physics simulation incurs a one-time initialization cost of 25.1 s, after which policy inference requires approximately 0.14 s/frame.

\begin{figure*}[!htbp]
\centering
\includegraphics[width=\linewidth]{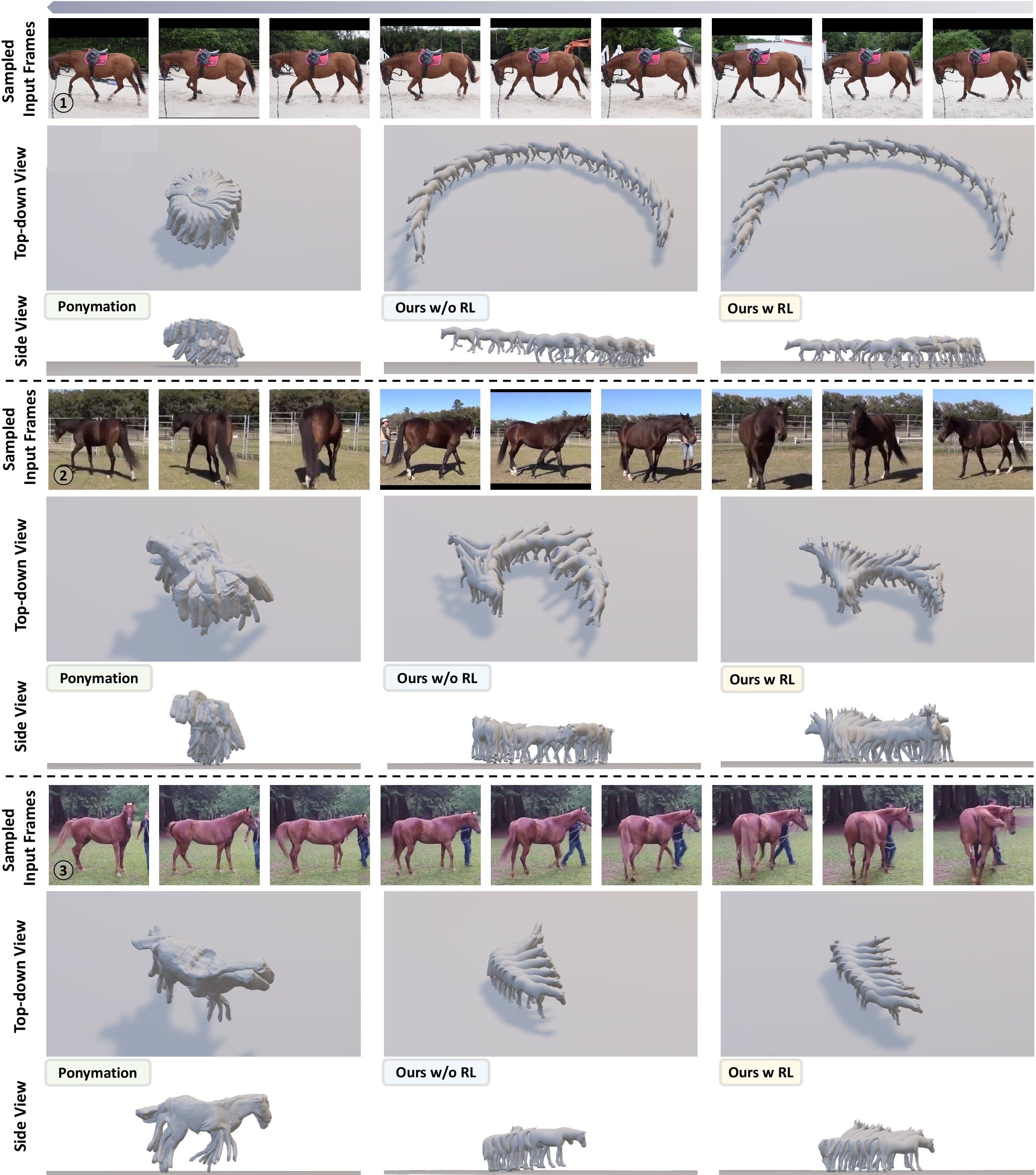}
\caption{Qualitative comparison for in-the-wild global motion reconstruction. PhysPony yields realistic, metric-scale global trajectories, and physics-based refinement further enhances smoothness and contact fidelity. In contrast, prior vision-only methods~\cite{sun_ponymation_2024} often produce ``large-pony'' artifacts arising from weak structural constraints and lack of global awareness. Video frames proceed from right to left.}
\label{fig:qualitative_new}
\end{figure*}

\begin{figure*}[!htbp]
\centering
\includegraphics[width=\linewidth]{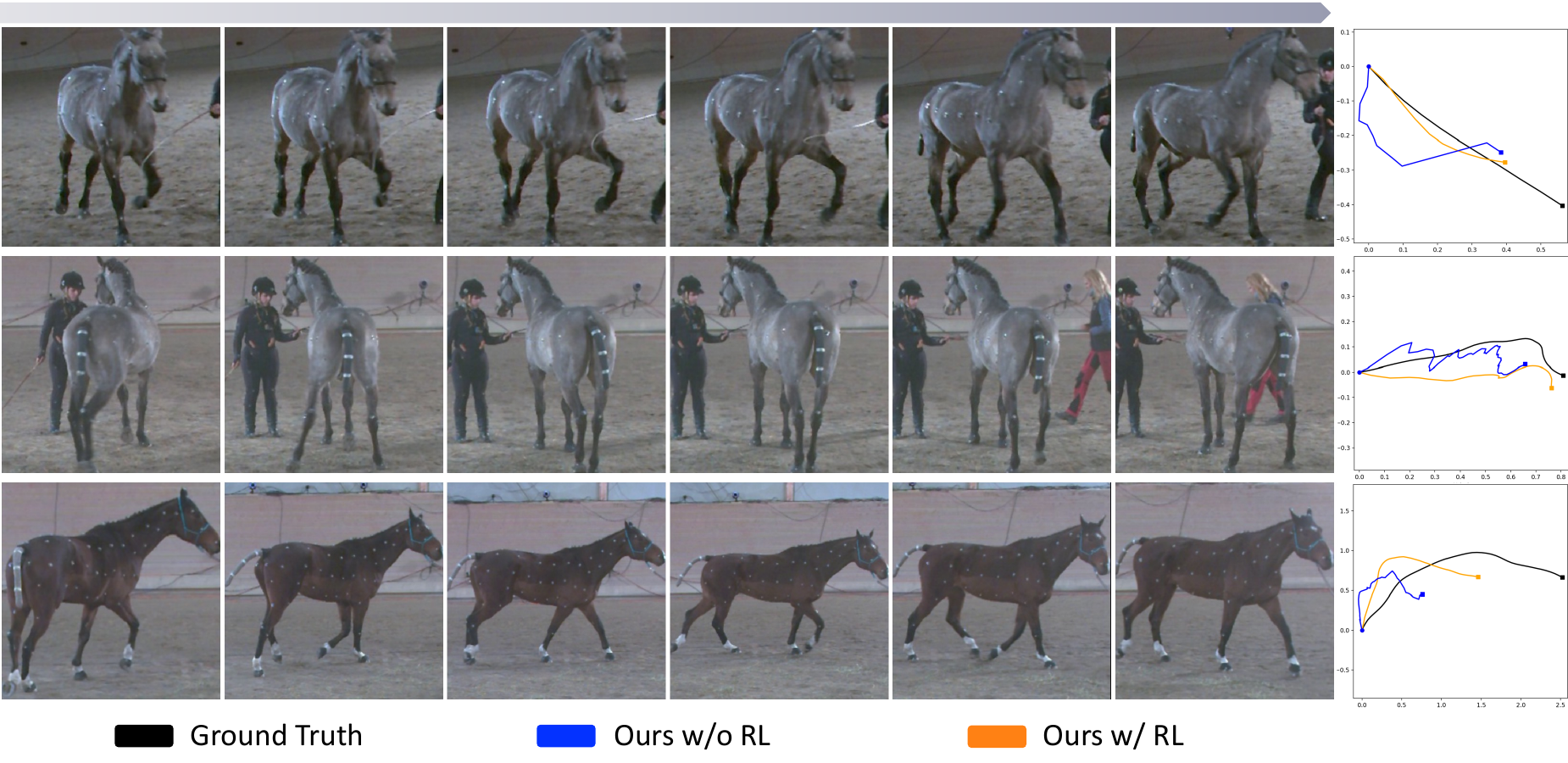}
\caption{Top-down visualization of metric-space global root trajectories after rigid alignment without scale. The raw kinematic reconstruction (blue) exhibits noisy and drifting motion, while physics refinement (orange) produces smoother trajectories that better align with the ground-truth (black). Video frames proceed from left to right.}
\label{fig:ablate2}
\end{figure*}

\paragraph{Metrics.}
For in-the-wild evaluation where 3D ground-truth annotations are unavailable, we assess local pose accuracy using Keypoint-Transferred Probability of Correct Keypoints (KT-PCK@0.1)   \cite{kulkarni2020articulation}. Note that we report KT-PCK@0.1 only for the kinematic reconstruction stage. After physics-based refinement, the simulator adjusts the motion to satisfy dynamic and contact constraints, decoupling it from the original noisy camera predictions used for 2D reprojection. To evaluate physical plausibility in the absence of a known ground plane, we report Foot Height Variance (FHV), defined as the variance of the lowest mesh vertex height over time~\cite{feng2025physhmr}. A lower variance indicates stable contact without floating or floor penetration, serving as a robust proxy for physical realism.

For mocap sequences where 3D ground truth is available, we report standard motion metrics. Procrustes-Aligned Mean Per Joint Position Error (PA-MPJPE, m) and Procrustes-Aligned Mean Per Joint Velocity Error (PA-MPJVE, m/s) measure pose and velocity accuracy after removing global similarity transformations, isolating local articulation. Root Translation Error (RTE, m) evaluates the accuracy of the recovered global trajectory in metric space after rigid alignment without scale~\cite{wang2024tram, zhang2025humanmmglobalhumanmotion}. Acceleration Jitter ($10^{-3} m/s^3$) quantifies motion smoothness via the third-order temporal derivative of joint positions~\cite{zhang2025humanmmglobalhumanmotion}. To capture contact artifacts, we also report Foot Sliding (FS, cm), defined as the average displacement of foot vertices during ground contact, and Ground Penetration (GP, cm), which measures mesh geometry below the ground plane. Together, these metrics quantify improvements in motion smoothness, trajectory accuracy, and physical plausibility from physics-based refinement.
\begin{table}[!htpb]
  \centering
  \caption{Quantitative evaluation on in-the-wild datasets.}
  \label{tab:loss-wild}
  \setlength{\tabcolsep}{6pt}
  \begin{tabular}{l|c|c}
    \toprule
    & \textbf{PASCAL} & \textbf{AnimalMotion}\\
    \cmidrule(lr){2-2} \cmidrule(lr){3-3}
    Method & KT-PCK@0.1 $\uparrow$ & FHV$\downarrow$ \\
    \midrule
    MagicPony   & 42.9 & 1.734 \\
    Ponymation  & 48.0 & 1.597 \\
    \midrule
    Ours w/o RL & \textbf{50.8} & 1.103 \\
    Ours w/ RL  & -- & \textbf{0.884} \\
    \bottomrule
  \end{tabular}
\end{table}

\paragraph{Quantitative Results on In-the-Wild Data.}
As shown in Table~\ref{tab:loss-wild}, our kinematic backbone (Ours w/o RL) outperforms prior methods in 2D pose accuracy, demonstrating the strength of our reconstruction prior. Our full pipeline (Ours w/ RL) achieves the lowest Foot Height Variance, reducing the variance by over 43\% compared to Ponymation. This suggests that while kinematic baselines often exhibit artifacts such as floor penetration and floating gaits, our physics-based refinement produces more stable and physically grounded motion.

\begin{table*}[h]
\centering
\caption{Quantitative comparison between kinematically reconstructed motion and physics-refined motion on mocap sequences. Lower values are better for all metrics.}
\label{tab:evaluation_results_transposed}
\begin{tabular}{@{}l|c|c|c|c|c|c@{}}
\toprule
Method & PA-MPJPE (m) $\downarrow$ & PA-MPJVE (m/s) $\downarrow$ & Jitter ($10^{-3}m/s^{3}$)  $\downarrow$ & FS (cm) $\downarrow$ & GP (cm) $\downarrow$ & RTE (m) $\downarrow$ \\ 
\midrule
Ours w/o RL & \textbf{0.45} & 2.37 & 5.26 & 10.55 & 2.21 & 0.33 \\
Ours w/ RL & 0.48 & \textbf{1.44} & \textbf{0.46} & \textbf{1.59} & \textbf{0.00} & \textbf{0.31} \\
\bottomrule
\end{tabular}
\end{table*}

\paragraph{Qualitative Results on In-the-Wild Data.}
As shown in Fig.~\ref{fig:qualitative_new}, PhysPony reconstructs realistic, metric-scale global trajectories, while physics-based refinement further improves motion smoothness and contact stability. In contrast, prior vision-only methods~\cite{sun_ponymation_2024} often exhibit ``large-pony'' artifacts due to weak structural constraints in their template-free shape priors and the lack of global trajectory modeling. Remarkably, even without 3D ground-truth supervision, PhysPony maintains coherent body structure and physically plausible contact patterns over long video sequences. Under the same metric-scale anchoring used for all methods, the hSMAL structural prior provides an additional constraint on body scale and proportions. Please refer to the supplementary video for clearer visualization of the motion dynamics.

\paragraph{Global Motion Reconstruction on Mocap Data.}
Table~\ref{tab:evaluation_results_transposed} compares the kinematic reconstruction result with the physics-refined output on mocap sequences. Due to visual ambiguities in the center-cropped monocular videos, the raw kinematic predictions exhibit substantial temporal instability and contact artifacts, including high jitter and significant foot sliding. Physics refinement greatly reduces these artifacts, producing smoother motion and more stable contacts.\\
\begin{figure*}[!htbp]
\centering
\includegraphics[width=\linewidth]{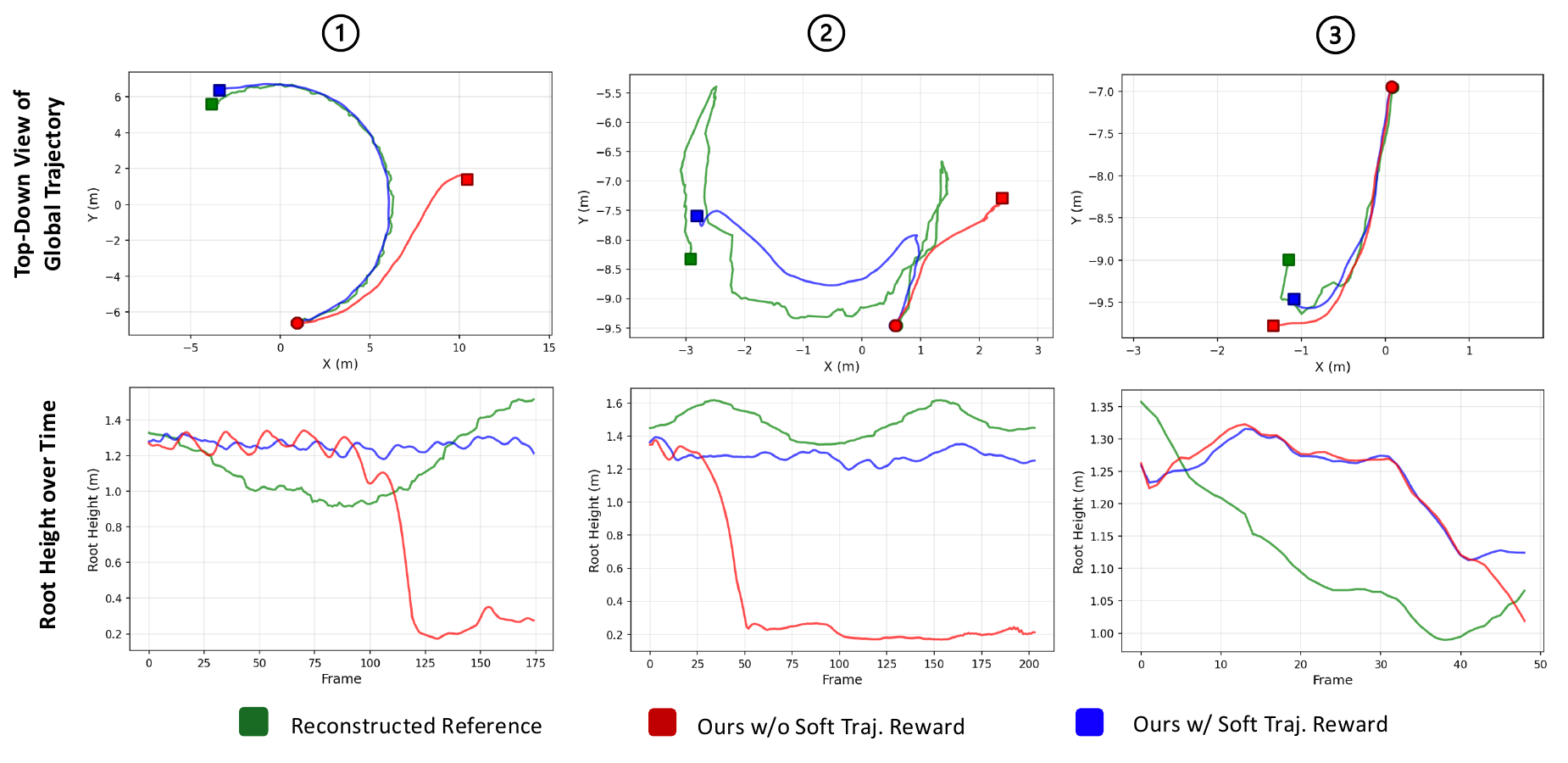}
\vspace{-1cm}
\caption{Effect of the Soft Trajectory Reward on Global Trajectory Tracking. 
The first row shows the top-down view of the metric global trajectory. Circular and square markers indicate the start and end points of the trajectory, respectively. The second row plots root height over time. Without the soft trajectory reward, the agent becomes unstable and tends to fall over during tracking.}
\label{fig:ablate}
\end{figure*}

Although the physics optimization introduces minor deviations in local pose, it improves the Root Trajectory Error (RTE), indicating more accurate recovery of the global trajectory. This improvement arises because the physics simulation enforces consistent contact dynamics and smooths noisy root velocity estimates from the kinematic stage. As illustrated in Fig.~\ref{fig:ablate2}, the raw kinematic trajectory contains noticeable noise and drift, whereas the physics-refined trajectory is substantially smoother and more closely aligned with the ground-truth motion.

\paragraph{Ablation Studies.}
We analyze the impact of the proposed soft trajectory reward in the physics-based motion refinement stage using challenging in-the-wild sequences from the AnimalMotion dataset, corresponding to the videos shown in Fig.~\ref{fig:qualitative_new}. As illustrated in Fig.~\ref{fig:ablate}, without this reward the RL policy becomes unstable. Strictly enforcing a position-matching objective causes the agent to overfit to non-physical kinematic artifacts, such as sudden root jitter, often leading to falls and early termination. Incorporating the soft trajectory reward instead encourages the policy to follow the overall motion trend rather than the exact noisy coordinates, resulting in more robust and stable tracking over long sequences.

\begin{figure}[!htbp]
    \centering
    \includegraphics[width=\linewidth]{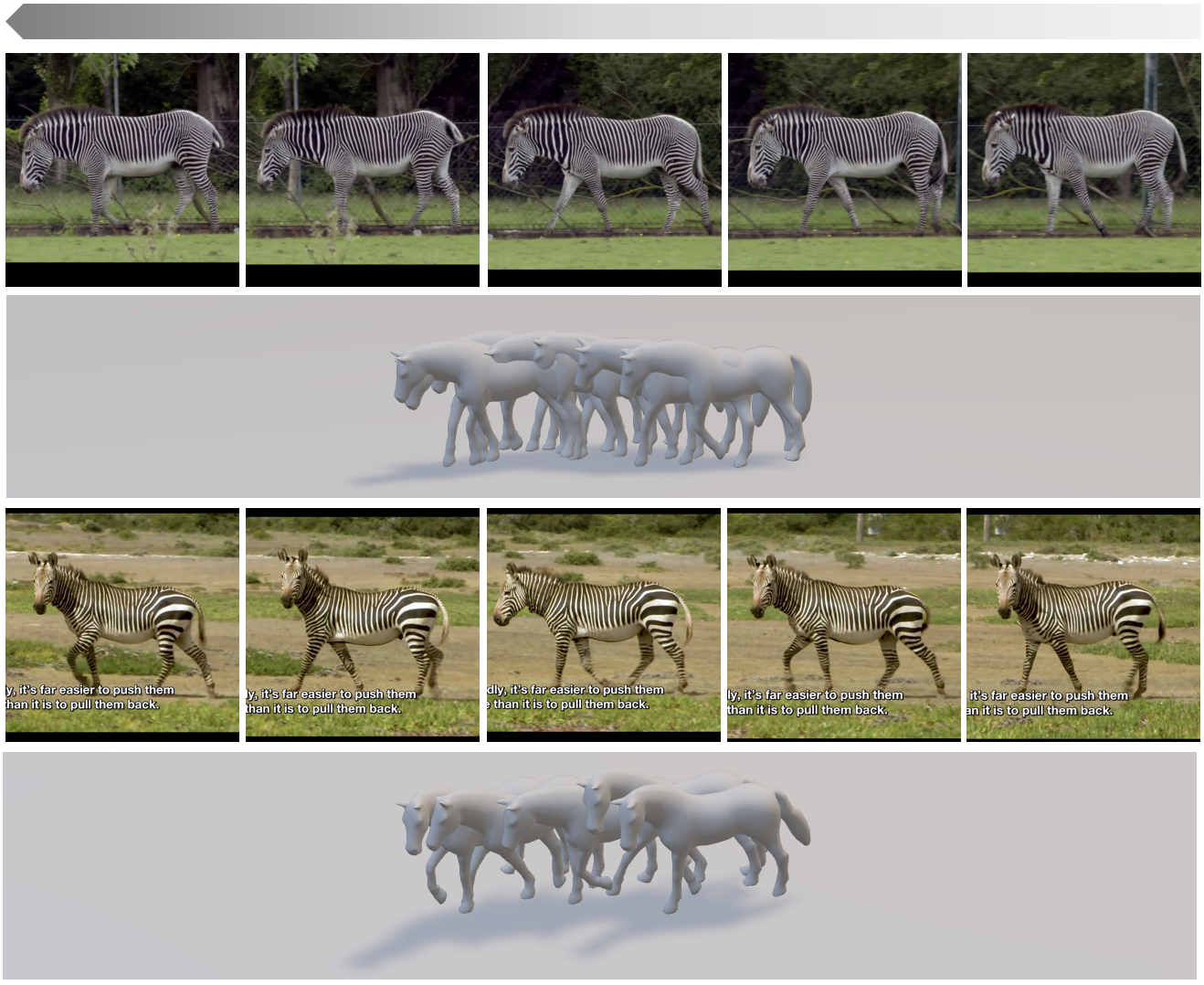}
    \caption{Zero-shot global motion reconstruction on in-the-wild zebra videos. Video frames proceed from right to left.}
    \label{fig:downstream}
\end{figure}

\paragraph{Application to Other Equine Species.}
Since the hSMAL template is applicable to animals in the equine family, PhysPony can be applied zero-shot to in-the-wild videos of other equine species. As shown in Fig.~\ref{fig:downstream}, our method reconstructs global motion from zebra video samples~\cite{zhong20254danimalfreelyreconstructinganimatable}, demonstrating zero-shot transfer to other equine species supported by the hSMAL morphology prior.

\section{Conclusion}
\label{sec:conclusion}
In this paper, we introduce PhysPony, a unified global-to-local framework for reconstructing physics-aware horse motion from in-the-wild monocular videos. The framework integrates three complementary components: a global trajectory estimation module that recovers metrically scaled root motion using foundation 4D reconstruction models, a local motion estimator that distills articulation and shape from strong template-based pose priors, and a physics-based test-time optimization stage that refines reconstructed motion by finetuning a mocap-pretrained tracking policy with soft trajectory rewards. Together, these components enable smooth, physically plausible, and dynamically coherent horse motion reconstruction in global metric space without requiring 3D ground-truth supervision.\\ 
\vspace{-0.5cm}
\paragraph{Limitations.}
While PhysPony demonstrates strong performance in producing stable and realistic motion, the current approach relies on fixed parametric template models (e.g., hSMAL), which may limit generalization to unseen species or skeletal topologies beyond the equine family. In addition, the quality of the recovered global trajectory depends on the robustness of off-the-shelf vision foundation models, which may still struggle in highly ambiguous in-the-wild scenarios, such as severe occlusion, rapid camera motion, animal motion blur, or incomplete observations. Such cases can lead to large reconstruction errors, producing infeasible kinematic motion outside the mocap distribution that would cause physics refinement to fail. Future work could explore automatic skeleton discovery and cross-species adaptation to relax template dependencies and improve generalization across diverse animal morphologies. Another promising direction is to learn generative global motion priors from large-scale synthetic trajectories derived from mocap and animation data to better guide global motion recovery under challenging visual conditions. Finally, in this work we focus on motion reconstruction rather than joint motion-scene reconstruction, which constrains the physics simulation environment to flat terrains. Incorporating explicit scene reconstruction and learned contact representations could move beyond the current flat-ground assumption, enabling more accurate motion recovery on diverse terrains.

\bibliographystyle{ACM-Reference-Format}
\bibliography{reference}

\end{document}